\documentclass[11pt]{article}

\usepackage[final]{acl}

\usepackage{times}
\usepackage{latexsym}
\usepackage{amsmath}
\usepackage{amssymb}
\usepackage{booktabs}
\usepackage{multirow}
\usepackage{tcolorbox}
\usepackage{listings}
\usepackage{multicol}

\usepackage[T1]{fontenc}

\usepackage[utf8]{inputenc}

\usepackage{microtype}

\usepackage{inconsolata}

\usepackage{graphicx}
\usepackage[linesnumbered,ruled,vlined]{algorithm2e}

\title{TESS: Template-Enhanced Speculative Sampling for High-Performance LLM Inference}

\author{
 \textbf{Yong Wu\textsuperscript{1,*}},
 \textbf{GuoZhi Zhao \textsuperscript{1}},
 \textbf{TengTeng Zhang\textsuperscript{1}}
\\
\\
 \textsuperscript{1}China Merchants Bank Artificial Intelligence Laboratory
\\
 \small{
       \textbf{Correspondence:} \href{mailto:wuyong139@cmbchina.com,gzzhao@cmbchina.com,zhangtengteng@cmbchina.com}{\texttt{\{wuyong139, gzzhao, zhangtengteng\}@cmbchina.com}
     }
  }
}

\begin{document}
\maketitle
\begin{abstract}
The autoregressive decoding process of large language models leads to high costs and slow inference speeds. Speculative sampling is a common way to speed up these models, but many current methods require training a separate draft model and using extra GPU memory. These requirements make it hard to quickly deploy models in many specific industries.

In this paper, we propose TESS (Template-Enhanced Speculative Sampling), an approach that speeds up inference without any extra training or memory overhead. We observed that in many fields, such as finance and medicine, a large portion of the output is fixed and follows a specific template. TESS uses these fixed sections as draft tokens and verifies them in a single forward pass with the target model. Additionally, its matching-based design naturally provides users with the flexibility to define custom suggested tokens, extending acceleration to partially predictable outputs. We implemented TESS within the vLLM engine to provide a simple solution that works alongside existing tools.

Experiments on Llama-3.1, DeepSeek R1, and Qwen3 show that TESS achieves a speedup of 1.1x to 4.6x. The acceleration improves as the template contains more fixed content. On general benchmarks like SOB, TESS provides a basic speed increase of about 50\%. In cases with a low ratio of fixed content, TESS is not as fast as EAGLE-3, but it still maintains a close level of performance. However, as the number of fixed fields increases, TESS significantly outperforms EAGLE-3. This makes our approach a low-cost and useful tool for improving model speed in production environments.
\end{abstract}

\section{Introduction}
With Large Language Models (LLMs)~\cite{openai2024gpt4technicalreport,touvron2023llamaopenefficientfoundation} rapidly expanding across various industries, their parameter counts frequently reach hundreds of billions, requiring a full-model forward pass for every generated token. This autoregressive nature inherently drives up inference costs, creating a significant deployment bottleneck for real-world applications.

Speculative sampling methods~\cite{leviathan2023fastinferencetransformersspeculative,chen2023acceleratinglargelanguagemodel,sun2024spectrfastspeculativedecoding} reduce the computational cost of model generation by generating and verifying tokens in an alternating manner. This enables the production of multiple tokens in a single inference step, which effectively accelerates generation speed and lowers latency. Traditional speculative sampling methods typically adopt a chain-like structure. Once a token in the draft sequence is rejected, all subsequent tokens become invalid, often resulting in a low acceptance rate. To improve the acceptance rate of draft tokens~\cite{chen2025cascadespeculativedraftingfaster,xia2023speculativedecodingexploitingspeculative,Santilli_2023}, recent research has adopted tree-structured drafting mechanisms~\cite{cai2024medusasimplellminference,chen2025sequoiascalablerobusthardwareaware}. 

Notably, N-gram~\cite{saxena2023prompt} is a built-in speculative decoding method in vLLM~\cite{kwon2023pagedattention} that drafts tokens by matching patterns in the prompt and previously generated tokens. Lookahead~\cite{zhao2024lookaheadinferenceaccelerationframework} accelerates generation in scenarios with abundant repetitive patterns by employing n-gram matching. Other concurrent works focus on model-based drafting: Medusa~\cite{cai2024medusasimplellminference} uses multiple MLP heads to predict tokens, while the Eagle series~\cite{li2024eagle,li2024eagle2,li2025eagle3} pushes the state-of-the-art by predicting hidden states through feature regression. Additionally, SSD~\cite{kumar2026speculativespeculativedecoding} improves efficiency by parallelizing generation and verification. Many of these cutting-edge techniques have been natively integrated into high-performance inference frameworks such as vLLM~\cite{kwon2023efficientmemorymanagementlarge}. As a leading ecosystem for LLM serving, vLLM leverages PagedAttention~\cite{kwon2023pagedattention} to maximize throughput and provides a versatile platform that supports a suite of speculative sampling methods, including Medusa and the Eagle series, to address various latency requirements.

However, most of the aforementioned models integrated into frameworks like vLLM require training a dedicated draft model. This incurs substantial training time costs and consumes extra GPU resources during inference, posing significant adaptation overhead and migration barriers for scenarios requiring rapid iteration. Furthermore, in vertical domain applications, we observe that output formats are often highly standardized, exhibiting significant ``structural redundancy.'' A significant portion of the content is predetermined and static, while only a small fraction requires real-time inferring by the model. 

A straightforward approach to this issue is ``naive splicing,'' where the model generates only dynamic content which is then manually inserted into static templates. However, this disrupts the continuity of the KV cache, weakening the model's control over the global context and often leading to formatting hallucinations or semantic fragmentation. To address this, we propose TESS (Template-based Speculative Sampling). TESS complements the existing speculative suite in vLLM by providing a zero-training, plug-and-play solution. Our method proposes deterministic template fields as draft tokens for immediate parallel verification by the target LLM. This approach not only accelerates inference in structured domains but also eliminates the need for training and maintaining a separate draft model.

\begin{figure}[t]
\centering
  \includegraphics[width=0.45\textwidth]{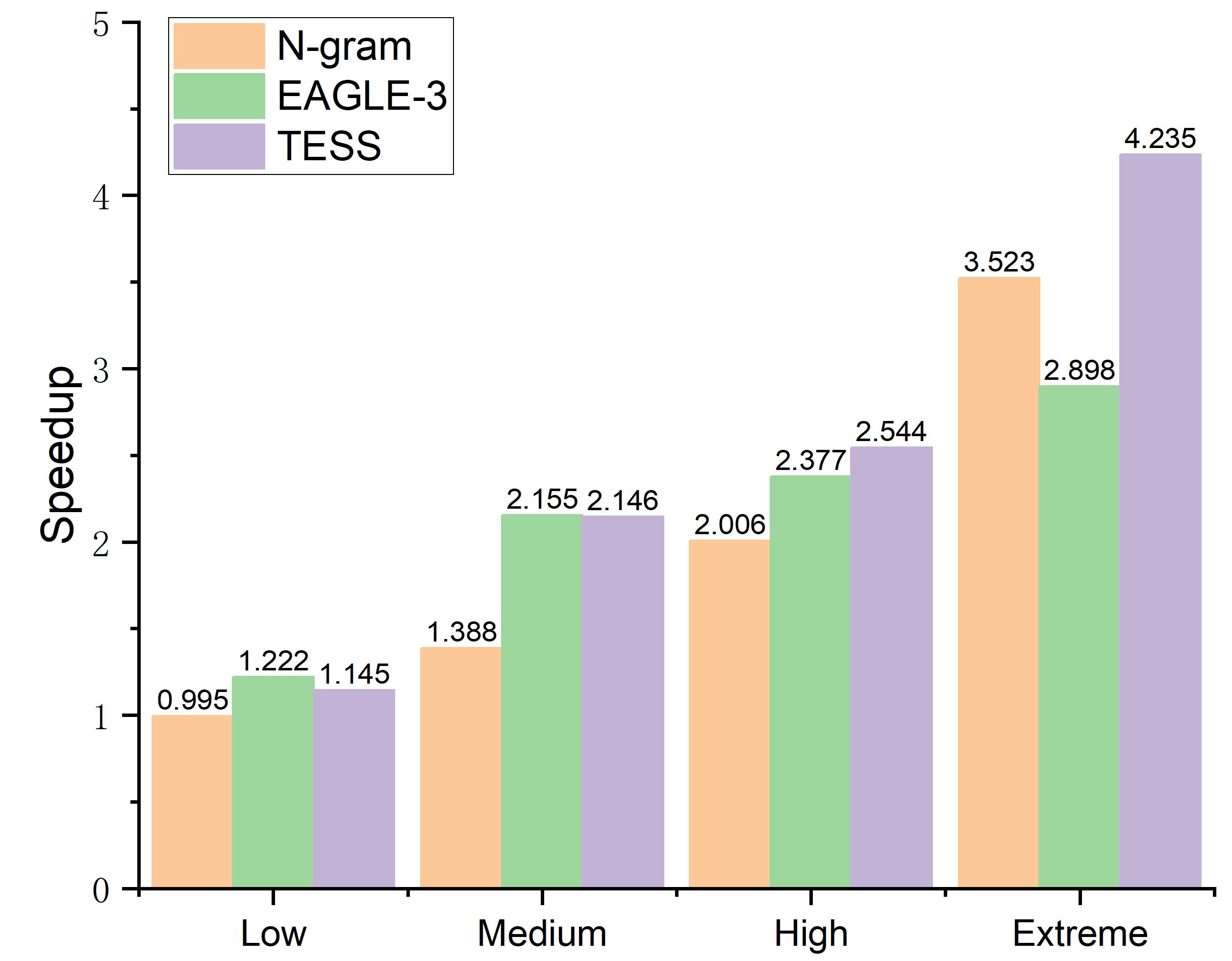}
  \caption{Comparison of inference speedup between N-gram, EAGLE-3, and TESS on the Qwen3 8B model. The performance is evaluated across four structural redundancy tiers (Low, Medium, High, and Extreme), representing varying proportions of deterministic fields. While EAGLE-3 maintains a slight lead in low-redundancy scenarios, TESS exhibits superior scaling characteristics, achieving a peak speedup of 4.235x in the Extreme scenario ($r\approx0.95$), significantly outperforming the model-based speculator.}
  \label{fig:speedup}
\end{figure}

Based on the aforementioned analysis, TESS provides several critical advantages over state-of-the-art speculative sampling methods:

\begin{itemize}
    \item \textbf{Efficiency through Redundancy Elimination:} TESS reduces inference time by skipping the generation of fixed text. As shown in Figure~\ref{fig:speedup}, TESS provides a speedup of 1.1x to 4.2x on the Qwen3-8B model~\cite{qwen3technicalreport}, depending on the amount of fixed content in the output. In scenarios with low fixed content, TESS achieves performance close to model-based methods like EAGLE-3. However, as the proportion of fixed content increases to High and Extreme levels, TESS significantly outperforms EAGLE-3. This shows that our method is more effective at handling highly structured or repetitive text.
    
    \item \textbf{Zero-Training and VRAM Efficiency:} Unlike methods such as EAGLE or Medusa that need extra draft models and GPU memory, TESS is a zero-parameter approach. It does not require any additional training or memory, making it an easy-to-use solution for any model or device. This portability allows TESS to be used immediately in new scenarios without the high cost of fine-tuning or managing extra hardware resources.
    
    \item \textbf{Task-Agnostic and Model-Agnostic Adaptability:} TESS shows high compatibility across different model architectures and new application scenarios. Unlike model-based methods that require specific training for each new target model, TESS is a zero-parameter solution that can be used with any large language model immediately. This makes it highly effective when moving to new industries or using new templates, as it does not require any fine-tuning or specialized draft models to work.
    
    \item \textbf{User-Defined Suggested Tokens:} Beyond static templates, the matching-based design of TESS naturally empowers users to provide custom suggested tokens. By incorporating user-defined tokens as static segments, TESS can directly draft from these high-confidence candidates.
\end{itemize}

\begin{figure*}[t]
  \includegraphics[width=\textwidth]{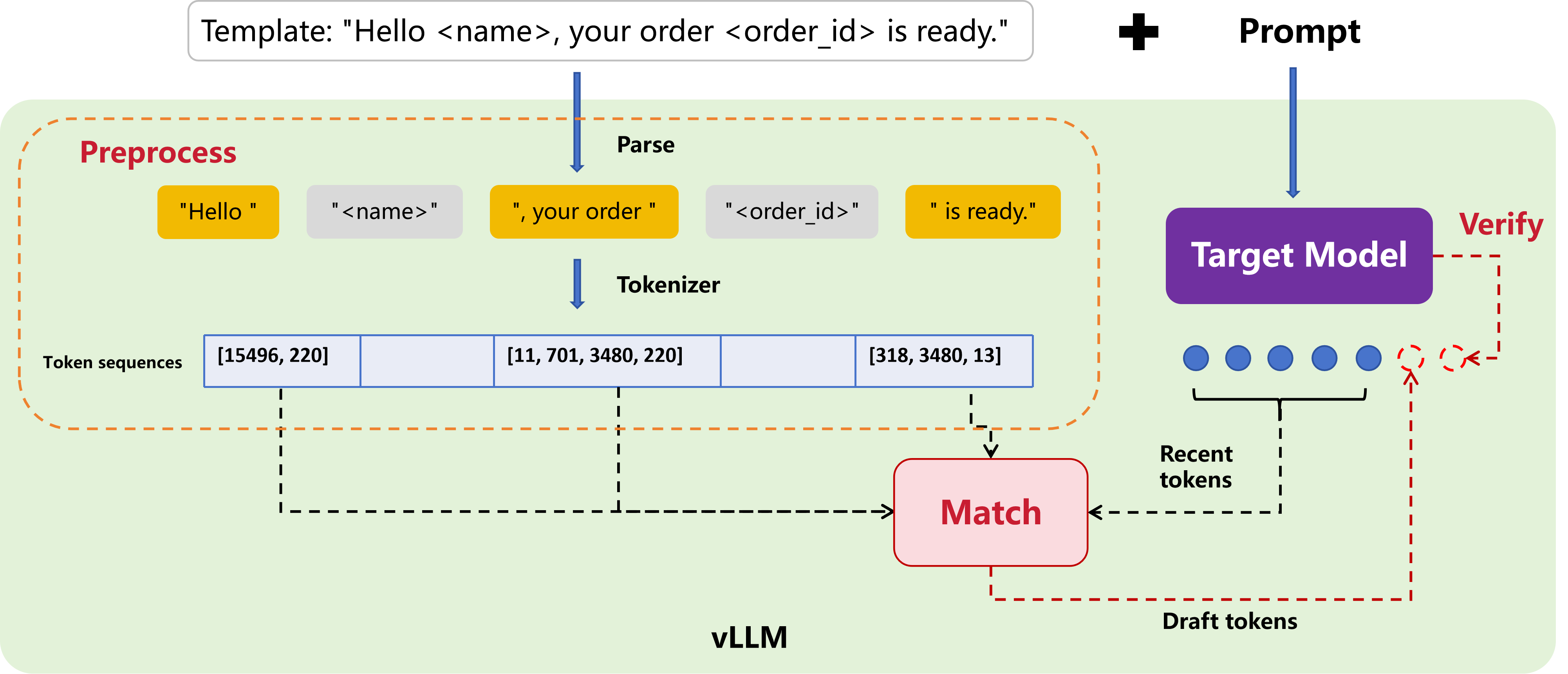}
  \caption{The TESS execution flow. The system first parses a template into pre-tokenized static segments. During inference, the Match module compares model-generated tokens with these static sequences. When a match is successful, TESS proposes the next fixed token block as a speculative draft. This allows the target model to verify many tokens at once, reducing the time spent generating fixed text and greatly increasing the overall speed.}
  \label{fig:architecture}
\end{figure*}

\section{Related work}
The increasing demand for efficient Large Language Model (LLM) serving has led to various optimization strategies. Model compression techniques, such as quantization~\cite{hubara2016quantized,shen2019qbert,kim2021ibert,frantar2023gpt,lin2026awq} and knowledge distillation~\cite{hinton2015distillingknowledgeneuralnetwork}, aim to reduce the precision of weights or the number of parameters to decrease the memory footprint and per-token latency. Attention optimizations have also been pivotal; FlashAttention~\cite{dao2022flashattention, dao2023flashattention2} optimizes GPU memory access patterns, while PagedAttention~\cite{kwon2023pagedattention} addresses memory fragmentation in the KV cache through segmented management, enabling high-throughput serving in frameworks like vLLM. While these methods optimize the computation of each token, they do not reduce the total number of autoregressive iterations required for generation.

Many subsequent works have improved upon this framework by optimizing the drafting process. One line of research focuses on feature reuse from the target model; for instance, Medusa~\cite{cai2024medusasimplellminference}, Hydra~\cite{ankner2024hydra}, and the EAGLE series~\cite{li2024eagle, li2024eagle2, li2025eagle3} employ lightweight heads to predict future hidden states or tokens based on the target model's internal representations. 

Another direction involves resource reuse. GLIDE and CAPE~\cite{du2024glidecapelowhasslemethod} focus on reusing the target model’s KV cache to minimize overhead. Other methods~\cite{hooper2024speedspeculativepipelinedexecution, li2025nearestneighborspeculativedecoding} employ layer skipping or early exits to reuse subsets of the target model's parameters for drafting, such as Draft \& Verify~\cite{Zhang_2024}. While these methods are effective for open-ended text, they often require task-specific training or struggle to exploit the structural determinism present in templates. In contrast, TESS leverages the deterministic nature of structural schemas as a zero-parameter draft source, specifically targeting structured output scenarios.

\begin{algorithm*}
\SetKwInOut{Input}{Input}
\SetKwInOut{Output}{Output}
\SetKwFunction{Match}{Match}
\SetKwFunction{Len}{len}
\SetKwFunction{FindMatchPos}{FindMatchPos}
\SetKwProg{Fn}{Function}{:}{}
\Input{A set of pre-tokenized static segments $\mathcal{S} = \{s_1, \dots, s_n\}$; Recently generated tokens $\mathbf{y}_{\text{rec}}$.} 
\Output{Speculative draft tokens $\hat{\mathbf{y}}$.}
\BlankLine

\Fn{\FindMatchPos($s, \mathbf{y}_{rec}$)}{
    \tcp{Identify the maximal suffix match between segment $s$ and $\mathbf{y}_{rec}$}
    $w_{max} \leftarrow \min(\Len(s), \Len(\mathbf{y}_{rec}))$\;
    \For{$w \leftarrow w_{max}$ \KwTo 1}{
        $pattern \leftarrow \mathbf{y}_{rec}[-w:]$\;
        \For{$i \leftarrow 0$ \KwTo $\Len(s) - w$}{
            \If{$s[i:i+w] = pattern$}{
                \KwRet $i + w, w$\;
            }
        }
    }
    \KwRet $-1, 0$\;
}

\Fn{\Match($\mathcal{S}, \mathbf{y}_{\text{rec}}$)}{
    $L_{max} \leftarrow \max_{s \in \mathcal{S}} \Len(s)$\;
    $\mathbf{y}'_{rec} \leftarrow \mathbf{y}_{\text{rec}}[-L_{max}:]$\; \tcp{Truncate for efficiency}
    $best\_pos \leftarrow -1, best\_len \leftarrow 0, s_{best} \leftarrow \emptyset$\;
    
    \ForEach{$s \in \mathcal{S}$}{
        $pos, len \leftarrow \FindMatchPos(s, \mathbf{y}'_{rec})$\;
        \If{$len > best\_len$}{
            $best\_pos \leftarrow pos, best\_len \leftarrow len, s_{best} \leftarrow s$\;
        }
    }
    \KwRet $s_{best}, best\_pos$\;
}
\caption{Speculative Draft Generation via Template Matching.}
\label{alg:tess}
\end{algorithm*}

\section{Preliminaries}
\subsection{Speculative Sampling}
Speculative sampling~\cite{leviathan2023fastinferencetransformersspeculative,chen2023acceleratinglargelanguagemodel,sun2024spectrfastspeculativedecoding} facilitates lossless acceleration by decoupling the autoregressive generation into two distinct phases: efficient drafting and parallel verification. Let $\mathcal{V}$ denote the vocabulary and $y_i \in \mathcal{V}$ be the $i$-th token in a sequence. We denote a subsequence as $y_{a:b} = (y_a, \dots, y_b)$. Given a prefix context $y_{1:j}$, the procedure is formally defined as follows:

\paragraph{Drafting Phase}
A computationally efficient draft model $M_d$ autoregressively proposes a candidate continuation $\hat{y}_{j+1:j+k}$ of length $k$. For each position $i \in \{1, \dots, k\}$, the draft model provides the conditional probability distribution:
\begin{equation}
    q_{i}(y) = P_{M_d}(y \mid y_{1:j}, \hat{y}_{j+1:j+i-1}).
\end{equation}

\paragraph{Verification Phase}
The target model $M_t$ performs a single forward pass over the concatenated sequence $(y_{1:j}, \hat{y}_{j+1:j+k})$ to compute the exact conditional distributions $p_{i}(y) = P_{M_t}(y \mid y_{1:j}, \hat{y}_{j+1:j+i-1})$ in parallel. Each candidate token $\hat{y}_{j+i}$ is sequentially accepted with an acceptance probability:
\begin{equation}
    \alpha = \min\left(1, \frac{p_{i}(\hat{y}_{j+i})}{q_{i}(\hat{y}_{j+i})}\right).
\end{equation}
If a token is accepted, the system moves to the next position. If a token is rejected at position $j+i$, the system samples a new token to replace $\hat{y}_{j+i}$ using the following residual distribution:
\begin{equation}
    p'_{i}(y) = \frac{\max(0, p_{i}(y) - q_{i}(y))}{\sum_{z \in \mathcal{V}} \max(0, p_{i}(z) - q_{i}(z))}.
\end{equation}
After a rejection, all remaining tokens in the draft are discarded. This method is mathematically proven to maintain the same output distribution as standard autoregressive decoding~\cite{leviathan2023fastinferencetransformersspeculative}.

\section{Template-Enhanced Speculative Sampling (TESS)}
TESS uses a template-based strategy to speed up model inference. The main idea is to use the fixed parts of a template to skip redundant steps in the generation process. As shown in Figure~\ref{fig:architecture}, TESS works in two main steps: offline preprocessing and online speculative decoding.

During the preprocessing step, we take a template $\mathcal{T}$ that has placeholders like \texttt{<name>}. TESS uses regular expressions to split this template into static segments and dynamic slots. These static segments are then turned into token sequences $\mathcal{S} = \{s_1, s_2, \dots, s_n\}$ using the target model's tokenizer.

At inference time, the model generates tokens one by one. For each step, TESS checks the recently generated tokens and tries to match them with the saved static segments. When a match is found, TESS proposes the next part of the static segment as a draft. The target model then verifies these tokens in one parallel pass. If they are accepted, they are added to the output immediately. This allows the model to skip several inference steps and finish the task much faster.

\subsection{Template Matching Mechanism}
The efficiency of TESS hinges on its ability to accurately align the model's real-time output with the predefined template. After the initial parsing stage, TESS maintains a collection of static token sequences. We define a matching function to retrieve the optimal fixed-field subsequence based on the most recently generated tokens. This process is formally defined as:
\begin{equation}
  \label{eq:Match}
  (s_{\text{best}}, p^*) = \text{Match}(\mathcal{S}, \mathbf{y}_{\text{rec}})
\end{equation}
where $\mathcal{S}$ denotes the set of pre-tokenized static sequences, and $\mathbf{y}_{\text{rec}}$ represents a window of the most recently generated tokens from the target model. The function returns $s_{\text{best}}$, the segment in $\mathcal{S}$ that yields the maximum overlap, and $p^*$, the corresponding offset position within that segment. This alignment ensures that the speculative draft is contextually consistent with the preceding dynamic generation. The detailed logic for this template matching is summarized in Algorithm~\ref{alg:tess}.

Following the identification of the optimal static segment $s_{\text{best}}$ and its corresponding anchor position $p^* \in \mathbb{N}$ via Algorithm~\ref{alg:tess}, TESS constructs the speculative draft $\hat{\mathbf{y}}$ by slicing the deterministic tokens following the match:
\begin{equation}
    \hat{\mathbf{y}} = s_{\text{best}}[p^* : \min(p^* + k, \text{len}(s_{\text{best}}))]
\end{equation}
where $k$ denotes the predefined speculative budget, which corresponds to the \textit{num\_speculative\_tokens} parameter in vLLM. This draft represents a high-confidence continuation derived directly from the structural template. The proposed tokens $\hat{\mathbf{y}}$ are then submitted to the target model for a single parallel verification pass. By decreasing the time spent on generating these fixed structural parts, TESS reduces the total number of steps the model must take. This leads to much lower latency for tasks that require structured outputs.

\section{Experiments}
\textbf{Models}. We build our model using certain models provided by the official Eagle3~\cite{li2025eagle3} and AngelSlim~\cite{AngelSlim2025} open-source repositories. Constrained by available GPU memory, we conducted experiments on the following models: LLaMA-Instruct 3.1 8B~\cite{grattafiori2024llama3herdmodels}, DeepSeek-R1-Distill-LLaMA
8B~\cite{Guo_2025}, Qwen3~\cite{qwen3technicalreport} 8B, and 30B-A3B.

\textbf{Environment}. All experiments were performed on an A800 GPU, with inference served exclusively through the vLLM~\cite{kwon2023pagedattention} framework. We used a fixed \textit{temperature} of 0 and retained the default \textit{gpu\_memory\_utilization} settings throughout, as the tasks are deterministic and EAGLE-3 achieves its best acceleration at temperature 0, ensuring a fair comparison.

\textbf{Metrics}. Since the TESS method preserves the original model weights unchanged and operates purely via speculative sampling, we did not assess the model's output quality. Instead, we used the following metrics to evaluate its performance:
\begin{itemize}
    \item TPS (Tokens Per Second): This measures the generation speed of an individual request. It is calculated by dividing the total number of tokens in the model's output by the end-to-end latency of that specific query.
    \item Speedup Ratio: The ratio of TPS achieved by the tested methods to the TPS of the baseline model, indicating how much faster the  speculative sampling approach is relative to standard autoregressive decoding.
    \item Average Acceptance Length $\tau$: The average number of draft tokens accepted by the target model in a single verification pass.
\end{itemize}

\begin{table*}[t]
  \centering
  \caption{Inference speedup across varying deterministic field proportions.}
  \resizebox{\textwidth}{!}{
    \begin{tabular}{llccccccccccccc}
    \toprule
    \textbf{Model} & \textbf{Method} &\multicolumn{3}{c}{Low} &\multicolumn{3}{c}{Medium}&\multicolumn{3}{c}{High}&\multicolumn{3}{c}{Extreme} \\
    \hline
    & & TPS & Speedup & $\tau$ & TPS & Speedup & $\tau$ & TPS &  Speedup & $\tau$ & TPS & Speedup & $\tau$ \\
    \hline
    \textbf{LLaMA-Instruct 3.1 8B} & Baseline & 82.7 & & & 82.5 & & & 82.9 & & & 82.7 & &\\
    & N-gram & 81.4 & 0.984x & 1.29 & 117.9 & 1.429x & 3.82 & 162.5 & 1.960x & 4.89 & 269.2 & 3.255x & 5.73 \\
    & EAGLE-3 & 119.1 & \textbf{1.440x} & 1.88 & 219.1 & \textbf{2.656x} & 3.64 & 246.5 & \textbf{2.973x} & 4.0 & 274.4 & 3.318x & 4.47 \\
    & TESS & 95.5 & 1.155x & 1.78 & 198.9 & 2.411x & 3.97 & 213.8 & 2.579x & 4.03 & 337.8 & \textbf{4.085x} & 5.27 \\
    \textbf{DeepSeek R1 LLaMA 8B} & Baseline & 82.9 & & & 82.5 & & & 82.9 & & & 82.6 & & \\
    & N-gram & 82.1 & 0.990x & 2.13 & 167.4 & 2.029x & 4.36 & 232.0 & 2.799x & 5.16 & 331.3 & 4.011x & 5.84 \\
    & EAGLE-3 & 89.9 & \textbf{1.084x} & 1.43 & 114.9 & 1.393x & 1.84 & 109.9 & 1.326x & 1.83 & 116.5 & 1.410x & 2.1\\
    & TESS &  85.6 & 1.033x & 1.4 & 191.1 & \textbf{2.316x} & 3.89 & 251.6 & \textbf{3.035x} & 4.33 & 365.7 & \textbf{4.427x} & 5.55 \\
    \textbf{Qwen3 8B}  & Baseline & 81.6 & & & 81.4 & & & 81.8 & & & 81.6 & &\\
    & N-gram & 81.2 & 0.995x & 1.7 & 113 & 1.388x & 3.85 & 164.1 & 2.006x & 5.03 & 287.5 & 3.523x & 5.77 \\
    & EAGLE-3 & 99.7 & \textbf{1.222x} & 1.46 & 175.4 & \textbf{2.155x} & 2.74 & 194.4 & 2.377x & 3.03 & 236.5 & 2.898x & 3.71 \\
    & TESS & 93.4 & 1.145x & 1.89 & 174.7 & 2.146x & 3.77 & 208.1 & \textbf{2.544x} & 4.21 & 345.6 & \textbf{4.235x} & 5.55 \\
    \textbf{Qwen3 30B-A3B} & Baseline & 58.1 & & & 58.0 & & & 58.5 & & & 58.3 & & \\
    & N-gram & 155.7 & 2.680x & 4.03 & 84 & 1.448x & 3.86 & 121.7 & 2.080x & 5.02 & 210 & 3.602x & 5.66 \\
    & EAGLE-3 & 173.8 & \textbf{2.991x} & 3.09 & 202.1 & \textbf{3.484x} & 3.52 & 212.0 & \textbf{3.624x} & 3.48 & 251.5 & 4.314x & 4.32 \\
    & TESS & 66.9 & 1.151x & 1.73 & 139.7 & 2.409x & 3.93 & 166.9 & 2.853x & 4.19 & 270.2 & \textbf{4.635x} & 5.34 \\
    \bottomrule
  \end{tabular}
  }
  \label{tab:accents}
\end{table*}

\subsection{Dataset Construction}
The performance of TESS depends on the proportion of deterministic fields in the output. To evaluate this, we built a benchmark with four redundancy tiers ($r \in \{0.2, 0.5, 0.75, 0.95\}$) across 20 industrial scenarios, such as financial auditing and medical records. We used a curated pool of 120 professional keys and applied a semantic binding protocol to ensure that the values and keys are logically related. 

The fixed-token ratio $r$ is defined as:
\begin{equation}
    r = \frac{T_{\text{fixed}}}{T_{\text{fixed}} + T_{\text{dynamic}}}
\end{equation}
where token counts are estimated using a standard ratio of 4 characters per token for consistency across models. $T_{\text{dynamic}}$ is set to an average of 10 tokens per placeholder, while $T_{\text{fixed}}$ is calculated from the template's static text. The four redundancy levels are:
\begin{itemize}
    \item Low-Redundancy ($r \approx 0.2$): Templates consist of compact key-value pairs with minimal fixed text, similar to simple API responses.
    \item Mid-Redundancy ($r \approx 0.5$): Placeholders wrapped in short metadata tags (for example, \textit{Field: <value>, verified in log''}).
    \item High-Redundancy ($r \approx 0.75$): Each field is placed inside a longer formal sentence, mimicking regulatory documents.
    \item Extreme-Redundancy ($r \approx 0.95$): The template contains only a single placeholder, with the rest of the text made up of long fixed sentences.
\end{itemize}

For each case, we created a prompt containing the JSON template and instructions requiring the model to preserve all static text while filling the placeholders. This allows us to accurately measure the speedup from skipping fixed segments. Detailed template examples are provided in Appendix~\ref{sec:appendix}.

\begin{table*}[t]
  \centering
  \caption{TPS, speedup ratio, and average accepted length $\tau$ 
at different levels of concurrency.}
  \resizebox{\textwidth}{!}{
    \begin{tabular}{llccccccccccccc}
    \toprule
    \textbf{Model} & \textbf{Method} &\multicolumn{3}{c}{$concurrency=1$} &\multicolumn{3}{c}{$concurrency=4$}&\multicolumn{3}{c}{$concurrency=8$}&\multicolumn{3}{c}{$concurrency=16$} \\
    \hline
    & & TPS & Speedup & $\tau$ & TPS & Speedup & $\tau$ & TPS &  Speedup & $\tau$ & TPS & Speedup & $\tau$ \\
    \hline
    \textbf{LLaMA-Instruct 3.1 8B} & Baseline & 82.5 & & & 79.5 & & & 77.0 & & & 68.4 & & \\
    & N-gram & 117.9 & 1.429x & 3.82 & 106.3 & 1.337x & 3.82 & 93.9 & 1.219x & 3.81 & 80.1 & 1.171x & 3.81 \\
    & EAGLE-3 & 221.8 & 2.688x & 3.64 & 191.1 & \textbf{2.404x} & 3.59 & 167.6 & \textbf{2.177x} & 3.57 & 114.6 & \textbf{1.675x} & 3.58 \\
    & TESS & 198.9 & 2.411x & 3.97 & 163.3 & 2.054x & 3.95 & 140.7 & 1.827x & 3.94 & 107.6 & 1.573x & 3.94 \\
    
    \textbf{DeepSeek R1 LLaMA 8B} & Baseline & 82.5 & & & 79.3 & & & 77.3 &  & & 68.7 & & \\
    & N-gram & 167.4 & 2.029x & 4.36 & 147.3 & 1.858x & 4.47 & 128.7 & 1.665x & 4.48 & 108.6 & 1.581x & 4.49 \\ 
    & EAGLE-3 & 114.2 & 1.384x & 1.84 & 101.3 & 1.277x & 1.81 & 88.4 & 1.144x & 1.81 & 77.6 & 1.130x & 1.80 \\
    & TESS & 191.1 & \textbf{2.316x} & 3.89 & 158.6 & \textbf{2.000x} & 3.82 & 136.9 & \textbf{1.771x} & 3.82 & 105.1 & \textbf{1.530x} & 3.82 \\
    
    \textbf{Qwen3 8B}  & Baseline & 81.4 & & & 78.1 & & & 75.5 & & & 70.9 & & \\
    & N-gram & 113 & 1.388x & 3.85 & 104 & 1.332x & 3.85 & 95.1 & 1.260x & 3.86 & 81.3 & 1.147x & 3.86 \\
    & EAGLE-3 & 176.0 & 2.162x & 2.74 & 160.1 & 2.050x & 2.66 & 150.3 & \textbf{1.991x} & 2.66 & 127.4 & \textbf{1.797x} & 2.66 \\
    & TESS & 175.4 & 2.155x & 3.77 & 149.5 & 1.914x & 3.68 & 131.7 & 1.744x & 3.61 & 109.1 & 1.539x & 3.61 \\
    
    \textbf{Qwen3 30B-A3B} & Baseline & 58.0 & & & 57.3 & & & 43.7 & & & 39.3 & & \\
    & N-gram & 84 & 1.448x & 3.86 & 67 & 1.169x & 3.85 & 53.1 & 1.244x & 3.85 & 40.9 & 1.041x & 3.85 \\
    & EAGLE-3 & 210.6 & \textbf{3.631x} & 3.52 & 130.4 & \textbf{2.276x} & 3.46 & 105.2 & \textbf{2.407x} & 3.47 & 83.5 & \textbf{2.125x} & 3.46 \\
    & TESS & 139.7 & 2.409x & 3.93 & 90.7 & 1.583x & 3.90 & 71.6 & 1.638x & 3.91 & 54.0 & 1.374x & 3.90 \\
    \bottomrule
  \end{tabular}
  }
  \label{tab:diff_thread}
\end{table*}

\begin{table*}[t]
  \centering
  \caption{Speedup ratio with varying numbers of speculative tokens.}
  \resizebox{\textwidth}{!}{
    \begin{tabular}{llccccccccccccc}
    \toprule
    \textbf{Model} & \textbf{Method} &\multicolumn{3}{c}{$num\_speculative\_tokens=5$} &\multicolumn{3}{c}{$num\_speculative\_tokens=10$}&\multicolumn{3}{c}{$num\_speculative
    \_tokens=20$}&\multicolumn{3}{c}{$num\_speculative\_tokens=30$} \\
    \hline
    & & TPS & Speedup & $\tau$ & TPS & Speedup & $\tau$ & TPS &  Speedup & $\tau$ & TPS & Speedup & $\tau$ \\
    \hline
    \textbf{LLaMA-Instruct 3.1 8B} & Baseline & 82.5 & & & 81.9 & & & 74.9 & & & 74.4 & & \\
    & N-gram & 117.9 & 1.429x & 3.82 & 123.9 & 1.513x & 5.83 & 113.7x & 1.518x & 5.83 & 113.0 & 1.519x & 5.83 \\
    & EAGLE-3 & 219.1 & \textbf{2.656x} & 3.64 & 202.8 & 2.476x & 4.13 & 139.1 & 1.857x & 3.99 & 112.0 & 1.505x & 4.04 \\
    & TESS & 198.9 & 2.411x & 3.97 & 217.8 & \textbf{2.659x} & 4.97 & 214.9 & 
    \textbf{2.869x} & 5.80 & 213.7 & \textbf{2.872x} & 5.80 \\
    \textbf{DeepSeek R1 LLaMA 8B} & Baseline & 82.5 & & & 82.2 & & & 74.7 & & & 74.5 & & \\
    & N-gram & 167.4 & 2.029x & 4.36 & 197 & 2.397x & 6.97 & 201.7 & 2.700x & 9.02 & 210.5 & 2.826x & 10.72 \\
    & EAGLE-3 & 114.9 & 1.393x & 1.84 & 94.5 & 1.150x & 1.86 & 65.4 & 0.876x & 1.84 & 52.4 & 0.703x & 1.85 \\
    & TESS & 191.1 & \textbf{2.316x} & 3.89 & 209.1 & \textbf{2.544x} & 200.3 & 4.85 & \textbf{2.681x} & 5.55 & 198.9 & \textbf{2.670x} & 5.55 \\
    \textbf{Qwen3 8B}  & Baseline & 81.4 & & & 81.2 & & & 79.4 & & & 78.6 & & \\
    & N-gram & 113 & 1.388x & 3.85 & 118.2 & 1.456x & 5.88 & 115.1 & 1.450x & 5.89 & 114.3 & 1.454x & 5.90 \\
    & EAGLE-3 & 175.4 & \textbf{2.155x} & 2.74 & 153.6 & 1.892x & 2.86 & 113.4 & 1.428x & 2.83 & 91.6 & 1.165x & 2.82 \\
    & TESS & 174.7 & 2.146x & 3.77 & 190.2 & \textbf{2.342x} & 4.71 & 195.7 & \textbf{2.465x} & 5.44 & 193.6 & \textbf{2.463x} & 5.44 \\
    \textbf{Qwen3 30B-A3B} & Baseline & 58.0 & & & 43.9 & & & 33.9 & & & 30.1 & & \\
    & N-gram & 84 & 1.448x & 3.86 & 68.4 & 1.558x & 5.91 & 53.7 & 1.584x & 5.87 & 47.9 & 1.591x & 5.87 \\
    & EAGLE-3 & 202.1 & \textbf{3.484x} & 3.52 & 180.1 & \textbf{4.103x} & 4.07 & 142.6 & \textbf{4.206x} & 4.06 & 122.1 & \textbf{4.056x} & 4.08 \\
    & TESS & 139.7 & 2.409x & 3.93 & 121.0 & 2.756x & 4.93 & 97.0 & 2.861x & 5.73 & 84.0 & 2.791x & 5.73 \\
    \bottomrule
  \end{tabular}
  }
  \label{tab:diff_speculative}
\end{table*}

\subsection{Performance Scaling across Redundancy Tiers}
We tested TESS, EAGLE-3, and N-gram~\cite{saxena2023prompt} using different ratios of fixed content. N-gram and EAGLE-3 are advanced methods already available in vLLM that provides strong acceleration. In our tests, we set $num\_speculative\_tokens = 5$ and used 200 samples for each ratio. The results are shown in Table~\ref{tab:accents}.

When the fixed content is low ($r \approx 0.2$), TESS shows a smaller speedup compared to EAGLE-3. However, when the ratio reaches $r \approx 0.5$, TESS achieves a speedup that is close to EAGLE-3. As the proportion of fixed fields increases to High and Extreme levels, TESS consistently performs better than EAGLE-3. Across all ratios, N-gram yields lower speedup than both EAGLE-3 and TESS, yet it maintains a relatively high average accepted length $\tau$. This is primarily because N-gram matches against the prompt and previously generated tokens, which incurs higher matching overhead and limits its overall efficiency despite accepting longer drafts. This trend confirms that TESS is particularly effective for tasks with high structural redundancy. 

Notably, even in scenarios where TESS exhibits a slightly lower overall speedup than EAGLE-3, it still maintains a longer average accepted length $\tau$. This is because TESS primarily accelerates the generation of fixed structural segments, while leaving dynamic content generation to the standard autoregressive process. 

\subsection{Speedup at different levels of concurrency}
To investigate the impact of concurrency, we evaluated TESS and EAGLE-3 at different concurrency levels on datasets with a fixed-token ratio of $r \approx 0.5$ and $num\_speculative\_tokens = 5$. The experimental results are summarized in Table ~\ref{tab:diff_thread}. It can be observed that TESS's speedup tends to decrease with growing concurrency; nevertheless, the acceleration remains consistently notable.

\begin{figure}[t]
\centering
  \includegraphics[width=0.45\textwidth]{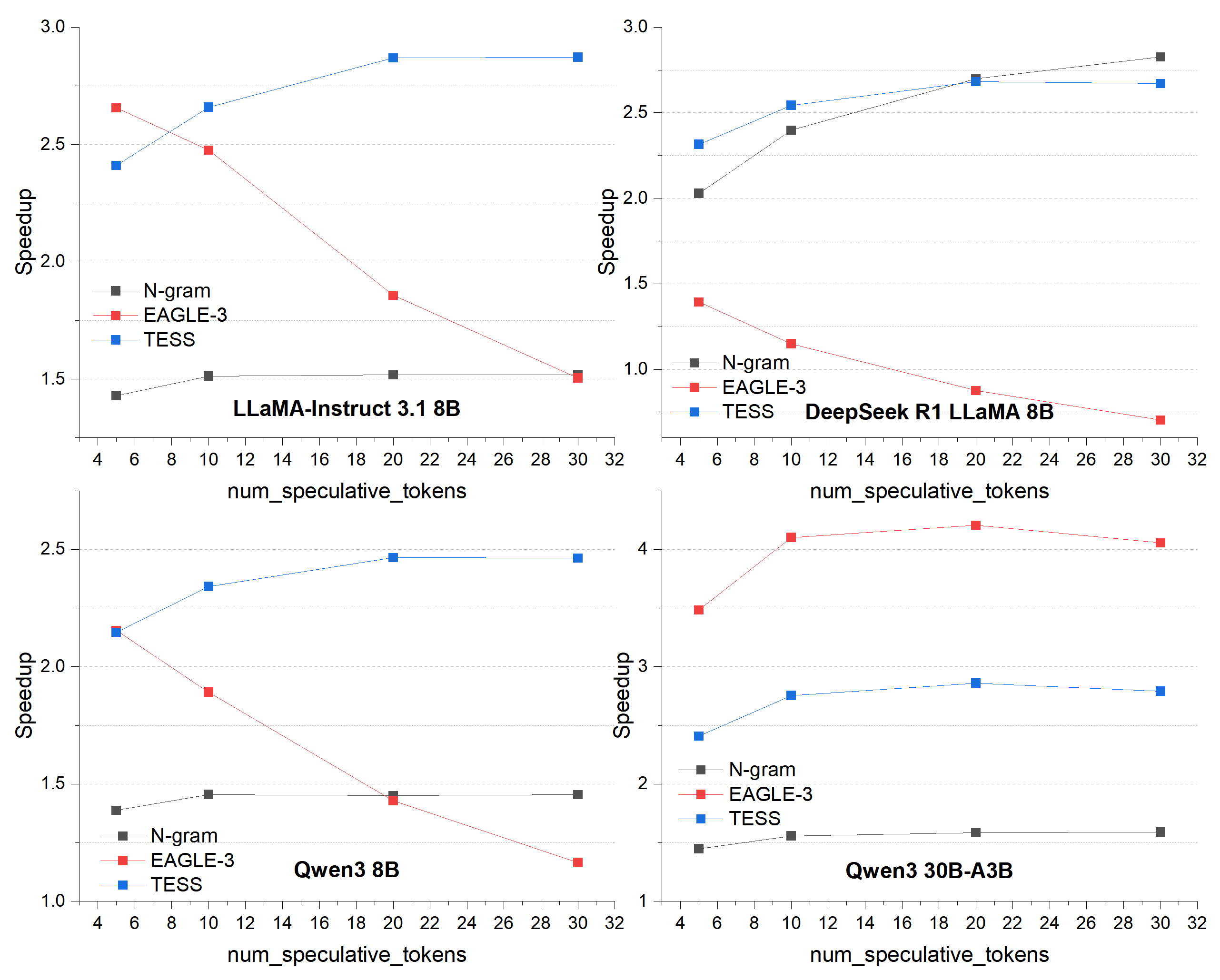}
  \caption{Speedup ratio with varying numbers of speculative tokens}
  \label{fig:speculative}
\end{figure}

\subsection{Speedup effects with varying numbers of speculative tokens}
We compared TESS, EAGLE-3 and N-gram across different $num\_speculative\_tokens$ settings using datasets with a fixed-content ratio of $r \approx 0.5$. The results are presented in Table~\ref{tab:diff_speculative} and Figure~\ref{fig:speculative}. TESS and N-gram both benefit from larger $num\_speculative\_tokens$ values, as their average accepted length and speedup increase with draft length. For 
TESS, this is because its template-matching strategy proposes the remaining tokens of a matched segment, allowing longer drafts to be fully utilized. For N-gram, longer drafts provide more opportunities to match repeated patterns in the context. Conversely, EAGLE-3 performs better with smaller values, as the 
acceptance probability of its draft tokens drops with sequence length while the computing cost grows.

\begin{table*}[t]
  \centering
  \caption{Evaluation on the datasets: InstructIE, X-LAM and SOB}
  \resizebox{\textwidth}{!}{
    \begin{tabular}{llcccc}
    \toprule
    \textbf{Datasets} & \textbf{Method} & \textbf{LLaMA-Instruct 3.1 8B} & \textbf{DeepSeek R1 LLaMA 8B} & \textbf{Qwen3 8B} & \textbf{Qwen3 30B-A3B} \\
    \hline
    InstructIE (EN) & TESS & 1.141x & 1.131x & 1.192x & 1.251x\\
    InstructIE (ZH) & TESS & 1.113x & 1.096x & 1.175x & 1.033x\\
    X-LAM & TESS & 1.129x & 1.054x & 1.156x & 1.165x \\
    SOB & TESS & 1.464x & 1.404x & 1.445x & 1.546x \\
    \bottomrule
  \end{tabular}
  }
  \label{tab:real_world}
\end{table*}

\begin{table*}[t]
  \centering
  \caption{TESS+EAGLE-3 performance at concurrency = 1, compared with EAGLE-3 and TESS.}
  \resizebox{\textwidth}{!}{
    \begin{tabular}{lcccccccccccccccccc}
    \toprule
    \textbf{Model} &\multicolumn{3}{c}{Baseline}&\multicolumn{3}{c}{EAGLE-3}& \multicolumn{3}{c}{TESS} & \multicolumn{3}{c}{TESS+EAGLE-3} \\
    \hline
    & TPS & Speedup & $\tau$ & TPS & Speedup & $\tau$ & TPS &  Speedup & $\tau$ & TPS & Speedup & $\tau$ \\
    \hline
    \textbf{LLaMA-Instruct 3.1 8B} & 82.5 & & & 221.8 & 2.688x & 3.64 & 198.9 & 2.411x & 3.97 &  226.8 & \textbf{2.749x} & 3.87 \\
    
    \textbf{DeepSeek R1 LLaMA 8B} & 82.5 & & & 114.2 & 1.384x & 1.84 & 191.1 & \textbf{2.316x} & 3.89 & 159.3 & 1.931x & 2.61 \\
    
    \textbf{Qwen3 8B}  & 81.4 & & & 176.0 & 2.162x & 2.74 & 175.4 & 2.155x & 3.77 & 190.9 & \textbf{2.345x} & 3.06 \\
    
    \textbf{Qwen3 30B-A3B} & 58.0 & & & 210.6 & \textbf{3.631x} & 3.52 & 139.7 & 2.409x & 3.93 & 202.7 & 3.495x & 3.61 \\
    \bottomrule
  \end{tabular}
  }
  \label{tab:tess_eagle}
\end{table*}

\subsection{Validation in Actual Applications}
Beyond controlled synthetic environments, structured output redundancy is pervasive in diverse industrial applications. To validate the practical efficacy and generalizability of TESS, we further evaluated our framework on three widely-recognized datasets: InstructIE~\cite{DBLP:journals/corr/abs-2305-11527}, X-LAM~\cite{liu2024apigen} and SOB~\cite{singh2026sob}. InstructIE is a comprehensive benchmark designed for universal information extraction (IE), requiring models to synthesize entities and relations into strictly formatted JSON structures. X-LAM represents the state-of-the-art in function-calling and agentic workflows; for our evaluation, we sampled the first 2,000 entries of the \textit{xlam-function-call-60k} subset to ensure a diverse yet computationally representative test suite. SOB evaluates schema-compliant JSON generation across text, image, and audio modalities with an emphasis on value correctness; in our experiments, we use only its text subset. We provide the full construction protocol and template examples in Appendix~\ref{app:template_construction}.

Statistical analysis of these ground-truth sequences reveals a consistent fixed-token ratio ($r$) of approximately 15\%–20\% for InstructIE and X-LAM, while SOB exhibits a higher proportion of fixed fields, leading to more pronounced speedups. As shown in Table~\ref{tab:real_world}, the acceleration observed on these benchmarks closely aligns with our synthetic results at corresponding redundancy levels, confirming that TESS delivers predictable and reliable speedups in real-world structured-output scenarios without task-specific fine-tuning.

\section{Discussion}
To further explore the limits of inference acceleration, we investigated a hybrid configuration: TESS + EAGLE-3. The intuition is to establish a dual-track pipeline where TESS handles deterministic structural segments and EAGLE-3 manages the non-fixed content. At each decoding step, TESS first attempts to match recently generated tokens against the pre-tokenized static segments. If a match is found, it proposes the corresponding fixed tokens as the draft; otherwise, the system falls back to EAGLE-3 for the non-fixed portions. Our goal was to combine the strengths of template-based and model-based drafting.

As shown in Table~\ref{tab:tess_eagle}, on Qwen3-8B and LLaMA-Instruct 3.1 8B, the hybrid achieves a speedup exceeding that of either method alone. This indicates that on certain models, jointly combining the two methods has the potential to outperform both individual approaches.

\section{Conclusion}
\label{sec:conclusion}
In this paper, we introduced TESS, a training-free speculative decoding framework designed to accelerate structured LLM inference. By reducing the time spent on generating fixed structural parts, TESS effectively lowers the overall inference latency. Our evaluations demonstrate that the acceleration gains of TESS are directly proportional to the structural density of the output, yielding significant speedups as the ratio of fixed fields increases. 

TESS distinguishes itself through several key systemic advantages: it requires no additional training, incurs zero extra VRAM overhead, and exhibits high portability across diverse vertical domains. Furthermore, we found that TESS is particularly effective when configured with a larger speculative budget (\textit{num\_speculative\_tokens}), as the structural templates provide reliable candidates for multi-token verification without the uncertainty associated with traditional draft models.

\section*{Limitations}
Although TESS is effective, it has some limitations. Its performance depends on the amount of fixed content in the template. For tasks that involve a lot of unpredictable text or long reasoning steps, such as Chain-of-Thought, TESS may not provide much speedup, and other methods might be more suitable. However, TESS still fills an important gap in industrial model serving. For sectors like finance, medicine, and law that use very formal and standard report formats, TESS provides a reliable and low-cost way to handle high-volume data. Its ability to work with new models and new scenarios without any extra training remains a major advantage for practical use.

\bibliography{custom}

\appendix

\section{Appendix}
\subsection{Template Examples for Controlled Synthetic Datasets}
\label{sec:appendix}

To provide a clear understanding of the synthetic tiers used in our experiments, we present representative samples for each redundancy level $r$. As shown in Table~\ref{tab:template_of_scenarios}, Each sample includes the JSON template and the corresponding target topic.

\begin{table*}[t]
\centering
\caption{Representative JSON templates across four redundancy tiers. Tier 3 and 4 simulate high-redundancy administrative and industrial reporting scenarios.}

\begin{minipage}[t]{0.48\textwidth}
    \begin{tcolorbox}[title=Low-Redundancy ($r \approx 0.2$), height=4.5cm]
    \scriptsize
    \begin{lstlisting}[basicstyle=\ttfamily, breaklines=true]
{
  "languages": "<languages>",
  "emergency_contact": "<emergency_contact>",
  "patient_name": "<patient_name>",
  "diagnosis": "<diagnosis>",
  "email": "<email>"
}
    \end{lstlisting}
    \end{tcolorbox}
\end{minipage}
\hfill
\begin{minipage}[t]{0.48\textwidth}
    \begin{tcolorbox}[title=Mid-Redundancy ($r \approx 0.5$), height=4.5cm]
    \scriptsize
    \begin{lstlisting}[basicstyle=\ttfamily, breaklines=true]
{
  "listing_price": "Field: <listing_price>, 
  confirmed & saved",
  "bio": "Field: <bio>, checked & logged",
  "age": "Entry: <age>, on file records",
  "property_address": "Entry: <addr>, on file",
  "notes": "Value: <notes>, verified in log"
}
    \end{lstlisting}
    \end{tcolorbox}
\end{minipage}

\vspace{0.5cm}

\begin{minipage}[t]{0.48\textwidth}
    \begin{tcolorbox}[title=High-Redundancy ($r \approx 0.75$), height=7.5cm]
    \scriptsize
    \begin{lstlisting}[basicstyle=\ttfamily, breaklines=true]
{
  "marital_status": "Following comprehensive assessment, the current marital status entry is recorded: <marital_status>. Meets compliance standards and approved by authority.",
  "employment_type": "Through systematic evaluation process, the full-time, part-time, or contract is confirmed: <employment_type>. Confirmed; consistent with records.",
  "employee_id": "Following comprehensive assessment, the unique employee identifier entry is recorded: <employee_id>."
}
    \end{lstlisting}
    \end{tcolorbox}
\end{minipage}
\hfill
\begin{minipage}[t]{0.48\textwidth}
    \begin{tcolorbox}[title=Extreme-Redundancy ($r \approx 0.95$), height=7.5cm]
    \scriptsize
    \begin{lstlisting}[basicstyle=\ttfamily, breaklines=true]
{
  "marital_status": "Based on established protocols, the current marital status field is confirmed: <marital_status>. Confirmed; consistent with all related records and logs.",
  "summary": "A comprehensive summary has been compiled from authoritative sources. The consolidated information reflects the current state and includes all relevant details.",
  "status": "The current operational status has been verified through routine monitoring. All indicators confirm normal functioning.",
  "details": "Detailed supplementary information has been gathered for reference."
}
    \end{lstlisting}
    \end{tcolorbox}
\end{minipage}
\label{tab:template_of_scenarios}
\end{table*}

\subsection{Template Examples for real-world datasets}
\label{app:template_construction}
TESS requires a template that specifies the expected output structure. In this section, we describe how templates are constructed for the real-world datasets. All templates are derived solely from task-level schema or format specifications.

\paragraph{InstructIE.} 
The dataset defines a fixed output format for relation extraction, with three fields: \texttt{head}, \texttt{relation}, and \texttt{tail}. We use these field names and the surrounding JSON structure as static segments, and mark the values as placeholders:

\begin{lstlisting}[breaklines=true,basicstyle=\small\ttfamily]
{"head": <head>, "relation": <relation>, "tail": <tail>}
\end{lstlisting}

\paragraph{X-LAM.} 
Each task in the \textit{xlam-function-call-60k} subset includes a function-calling 
schema with a function name and an arguments object. We derive static segments 
from the JSON structure and field names:

\begin{lstlisting}[breaklines=true,basicstyle=\small\ttfamily]
{"name": <name>, "arguments": <arguments>}
\end{lstlisting}

\paragraph{SOB.} 
For SOB, each task provides a JSON schema that specifies the required fields and 
their types. We parse the schema's \texttt{properties} and \texttt{required} fields 
to generate a template. For example, given the schema:

\begin{lstlisting}[breaklines=true,basicstyle=\small\ttfamily]
{
  "type": "object",
  "properties": {
    "album_name": {"type": "string", ...},
    "album_artist": {"type": "string", ...},
    "featured_artist_name": {"type": "string", ...},
    "featured_artist_instrument": {"type": "string", ...},
    "residence_location": {"type": "string", ...},
    "residence_start_year": {"type": "integer", ...}
  },
  "required": ["album_name", "album_artist", "featured_artist_name", "featured_artist_instrument", "residence_location", "residence_start_year"],
  "additionalProperties": false
}
\end{lstlisting}

\noindent
we generate the following template:

\begin{lstlisting}[breaklines=true,basicstyle=\small\ttfamily]
{
  "album_name": <album_name>,
  "album_artist": <album_artist>,
  "featured_artist_name": <featured_artist_name>,
  "featured_artist_instrument": <featured_artist_instrument>,
  "residence_location": <residence_location>,
  "residence_start_year": <residence_start_year>
}
\end{lstlisting}

\noindent
The static segments are the JSON keys and punctuation; the placeholders correspond to the field values. This procedure is fully automatic: given a JSON schema, we extract the required field names and emit a template with one placeholder per field.

\end{document}